\documentclass[runningheads]{llncs}

\usepackage{accv}

\usepackage{accvabbrv}

\usepackage{graphicx}
\usepackage{booktabs}
\usepackage{amsmath}

\usepackage[pagebackref,breaklinks,colorlinks,citecolor=accvblue]{hyperref}

\begin{document}

\title{BRAID: Band-Gate Routed Attention with Interleaved Detail\\for Affordable Video Diffusion Transformers}

\titlerunning{BRAID for Affordable Video Diffusion Transformers}

\author{Bujiao Chen \and Wenyuan Yu \and Xiao Zheng \and Lansong Diao \and
Weibo Zhao \and Yinghan Li\inst{1}}
\authorrunning{B. Chen et al.}
\institute{Alibaba Group}

\maketitle

\begin{abstract}
Exact self-attention is the computational bottleneck of video diffusion
transformers: its cost grows quadratically with the spatiotemporal token
sequence while every other block scales linearly. This cost concentrates
video generation in well-resourced labs: a single
480p, 81-frame clip already requires a 32{,}760-token attention over the
whole latent. We present BRAID (Band-Gate Routed Attention with
Interleaved Detail), a sparse-linear attention module that replaces dense
self-attention with two complementary paths: a query-adaptive block-sparse
branch that evaluates exact softmax on selected key blocks under a fixed
budget, and a subband-gated linear complement that carries global context
across Haar wavelet subbands through learned per-head gains. A structural
sink reservation stabilizes the sparse normalizer, and a
denoise-progress-aware schedule reallocates one average block budget across
the sampling trajectory. On the full evaluation set (800 prompts, 5 seeds),
BRAID improves prompt following over its direct sparse predecessor SLA
(+0.0177 VQAScore) while remaining within a narrow margin of the
exact-attention reference, and on a single H20 GPU its average per-step
wall-clock time is 47.1\% lower than the exact-attention step of the same
network. An ablation retrained with the subband gains fixed at one drops
prompt following by 0.0905, identifying the band
gate as the mechanism carrying the improvement. For settings where compute
is scarce: roughly half the inference cost of a video diffusion
transformer at a quality operating point that moves toward, not away from,
the dense reference.
\keywords{video diffusion transformers \and sparse attention \and linear attention \and efficient computer vision \and low-resource deployment}
\end{abstract}

\section{Introduction}\label{sec:intro}

Video diffusion makes attention a geometry problem before it becomes a
kernel problem. A video DiT~\cite{peebles2023dit} attends over the entire
spatiotemporal token sequence at once, so its self-attention cost grows
quadratically in a token count that no windowing removes, while every
other term in the network scales linearly. At the fixed evaluation geometry of this paper
(Wan2.1-T2V-1.3B, 480p, 81 frames, $L=32{,}760$ tokens), dense
self-attention is about $73\%$ of the per-step arithmetic of the
exact-attention network; FlashAttention-class kernels~\cite{dao2022flash,dao2024flash2}
make such sequences memory-feasible but leave the quadratic arithmetic
intact. The practical consequence is a compute barrier: the cost of one
clip, multiplied by dozens of sampling steps and guidance branches, prices
video generation research out of low-resource settings.

BRAID attacks that dominant term directly, replacing dense self-attention
with a sparse-linear module defined at the attention-operator level and not
tied to a particular backbone. The design is a division of labor: a
sink-reserved, query-adaptive \emph{block-sparse branch} preserves exact
softmax interactions on a budget-accounted support; a \emph{subband-gated
linear branch} carries global context without forcing coarse layout and
fine detail to share one flat summary; and a denoising-progress schedule
reallocates one average block budget over the trajectory at fixed mean.

Our contributions: the BRAID module, and a shared-scope cost
decomposition against the dense reference and SLA at fixed geometry, with
a matched evaluation protocol separating arithmetic accounting from
quality and latency evidence.

\section{Related Work}\label{sec:related}

\textbf{Sparse and linear attention.} Sparse
Transformers~\cite{child2019sparse} established that structured attention
patterns can reduce the quadratic cost, and later designs differ mainly in
where the pattern comes from: static layouts combine local windows with a
few global positions~\cite{beltagy2020longformer,zaheer2020bigbird},
hashing selects candidate keys from content~\cite{kitaev2020reformer}, and
recent work selects the pattern per input, at inference time from observed
structure~\cite{jiang2024minference} or with the selection trained in the
loop~\cite{yuan2025nsa}. SLA~\cite{sla} is a published
sparse-linear video attention of this kind; we use it as the direct sparse
baseline. Linear attention~\cite{katharopoulos2020linear} replaces the full
attention matrix with feature-map summaries that scale linearly in token
count, and wavelet-space attention~\cite{zhuang2022wavspa} shows that
frequency-decomposed representations can structure attention computation;
the subband complement of BRAID occupies this space without replacing the
selected softmax entries. The contrast with SLA---cosine over
fp32-centered pooled descriptors vs.\ token-level dot-product pooling, a
reserved sink block, a trajectory-varying budget at fixed mean, and the
subband-gated complement vs.\ one flat global summary---is made precise in
Secs.~\ref{sec:sparse}--\ref{sec:schedule}.

\section{Method}\label{sec:method}

\begin{figure}[t]
\centering
\includegraphics[width=0.78\linewidth]{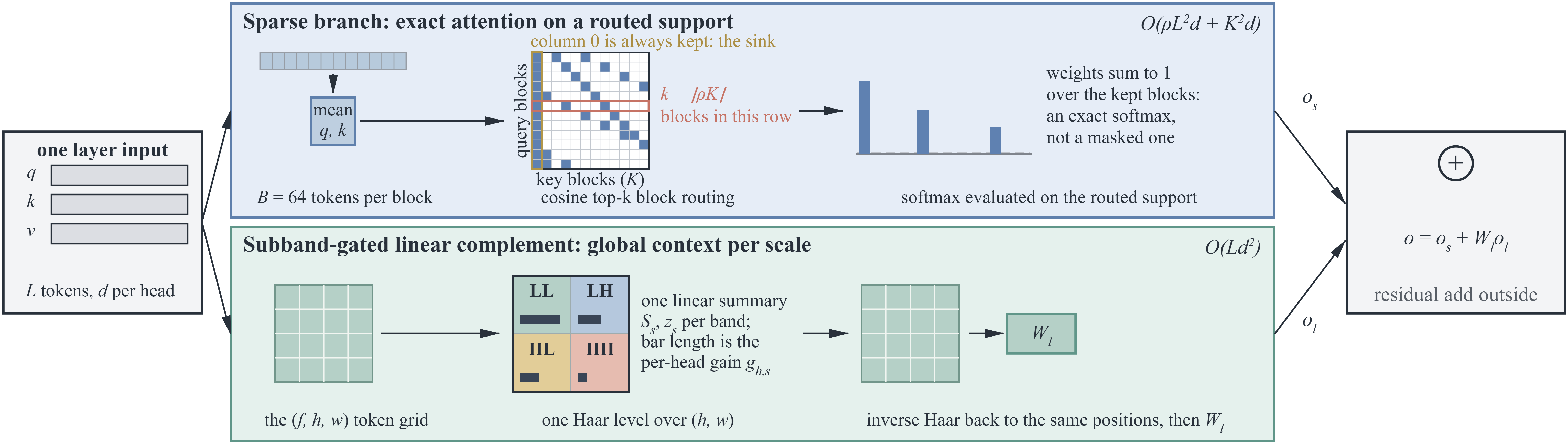}
\caption{BRAID's two paths: a sink-reserved block-sparse branch evaluating
exact softmax on a budgeted support, and a subband-gated linear complement
carrying global context through one Haar level with per-head gains.}
\label{fig:arch}
\end{figure}

Throughout, $L$ is the spatiotemporal token count of one video latent, $d$
the per-head dimension, $H$ the number of heads, $N$ the number of layers
re-using the module. The dense reference attention that BRAID replaces,
per batch element and head, is
$O^{*}=\mathrm{softmax}(QK^{\top}/\sqrt d)\,V$, which remains available as
the measurement oracle. BRAID replaces it with two cooperating paths,
shown in Figure~\ref{fig:arch}, under a per-step block budget that every
layer obeys, merged so that the added branches are inactive at the start
of fine-tuning. The method sits on the flow-matching formulation
of the base model~\cite{lipman2023fm,wan}
($x_\sigma=(1-\sigma)x_0+\sigma\varepsilon$, velocity target
$v=\varepsilon-x_0$).

\subsection{Block-Sparse Branch with a Linear Complement}
\label{sec:sparse}

The token sequence is partitioned into $K$ key blocks of width $k=64$ and
as many query blocks (final block possibly ragged); block descriptors are
per-block means of the query and key projections (overbar notation).
Routing scores every query block against every key block by the cosine
between the query descriptor and the mean-centered key descriptor,
\begin{equation}
s_{ij} \;=\; \frac{\bar q_i}{\lVert\bar q_i\rVert}\cdot
\frac{\bar k_j - m}{\lVert \bar k_j - m\rVert},
\qquad
\mathcal{T}(i) \;=\; \mathrm{TopK}_i\!\left[s_{ij}\right],
\quad k_{\mathrm{sel}}=\lfloor \rho K\rfloor,
\label{eq:routing}
\end{equation}
with $\rho$ the budget ratio, evaluated per batch element, head, and query
block. Centering the pooled descriptors rather than the tokens is exact
(linearity of the mean), so descriptors are formed in fp32 from the pooled
values without materializing a centered key tensor; cosine then ranks
blocks by direction rather than norm, which matters at small budgets where
a high-norm but irrelevant block would otherwise win a slot.

The sparse branch evaluates exact softmax attention restricted to the
selected support,
\begin{equation}
o_s(i) \;=\; \mathrm{softmax}_i\!\left[\frac{q_i\,{k_j}^{\top}}{\sqrt d}
\right]_{j\in\mathcal{T}(i)} v_{\mathcal{T}(i)},
\label{eq:sparse}
\end{equation}
the normalizer running over selected blocks only: the kernel implements a
genuine attention distribution on $\mathcal{T}(i)$, not a masked dense
attention. A \emph{sink reservation} forces block 0 into every support set
\emph{inside} the same budget: the reserved block is carved out of the
$k_{\mathrm{sel}}$ slots and displaces the lowest-ranked content block, so
the support stays at exactly $k_{\mathrm{sel}}$ blocks and the reservation
costs no extra arithmetic. Trained softmax concentrates mass on a few
leading positions; a row whose ranking drops that block has an
uncalibrated normalizer, which surfaced as flickering artifacts without
the reservation.

The linear branch accumulates a global summary,
$S=\sum_n \varphi(k_n)^{\top} v_n$, $z=\sum_n \varphi(k_n)$,
$o_l(i)=\varphi(q_i)\,S/(\varphi(q_i)\,z+\varepsilon)$,
with $\varphi$ a per-token feature map (softmax over the head dimension in
our runs), and the two branches merge as $o = o_s + W_l\,o_l$ through a
zero-initialized projection $W_l$. At initialization $W_l=0$, so the module
output equals the block-sparse branch exactly (dense attention on the
selected support), while the output responds to $W_l$ at first order since
$S$ and $z$ accumulate over all tokens.

\subsection{Subband-Gated Linear Complement}
\label{sec:subband}

The flat linear branch above mixes all scales into one
$d$-by-$d$ summary, so coarse layout and fine detail compete for the same
capacity. We instead separate scales before accumulation: each of $q,k,v$
is reshaped to the $(f,h,w)$ token grid and decomposed by one level of
orthonormal Haar wavelets over $(h,w)$, giving four subbands
$s\in\{\mathrm{LL},\mathrm{LH},\mathrm{HL},\mathrm{HH}\}$ at half
resolution; inside each subband an independent linear attention runs with
its own summary and normalizer, its output is scaled by a learnable
per-head gain $g_{h,s}$, and the inverse transform reconstructs,
\begin{equation}
y_s \;=\; g_{h,s}\cdot
\frac{\varphi(q_s)\,S_s}{\varphi(q_s)\,z_s+\varepsilon},
\qquad
o_l \;=\; \mathrm{IDWT}\!\left(y_{\mathrm{LL}},y_{\mathrm{LH}},
y_{\mathrm{HL}},y_{\mathrm{HH}}\right).
\label{eq:subband}
\end{equation}
One level of orthonormal Haar wavelets satisfies
$\mathrm{IDWT}(\mathrm{DWT}(x))=x$, and Parseval's identity distributes
the squared norm exactly over the four subbands: the split neither loses
nor invents information (odd extents are edge-padded and cropped). The
only learned freedom is the gain vector $g_{h,s}$: initialized to one
(identity), fine-tuning moves it to whatever trust per scale each head
warrants, with no hand-picked cutoff and no assumption that horizontal and
vertical detail bands are treated alike; the inverse transform writes the
three gated detail bands back to the same token positions as the gated
layout band---the detail returns \emph{interleaved}. The transforms are
adds and subtracts, $O(Ld)$, negligible against the $O(Ld^2)$ accumulation,
and the four per-subband accumulations of $L/4$ tokens each sum to the
flat cost: the band gate costs what the flat linear branch costs.

\subsection{Budget Schedule over the Sampling Trajectory}
\label{sec:schedule}

Not all steps need the same budget: early steps commit the spatial layout
and late steps settle detail, while the middle of the trajectory refines a
structure that is already decided. We make the top-$k$ ratio a
piecewise-linear function of the flow progress $r$ ($r=1$ at pure noise,
$0$ at clean) through three control points (start, mid, end), and choose
the accounting so the comparison against a flat baseline is exact in the
mean:
\begin{equation}
\rho_{\mathrm{avg}} \;=\; \frac{\rho_{\mathrm{start}} + 2\rho_{\mathrm{mid}}
+ \rho_{\mathrm{end}}}{4} \;\le\; \rho_{\mathrm{nominal}},
\label{eq:schedule}
\end{equation}
with equality whenever the trapezoidal mean of the control points equals
the nominal ratio. The default uses
$(0.19, 0.10, 0.20)$: both trajectory ends receive a fuller budget while
the middle pays for it, and the mean $0.1475$ stays \emph{below} the $0.15$
flat budget used for comparison---the mean is never raised to pay for the
fuller ends, so the comparison is conservative in the flat baseline's
favor. The schedule is applied identically in training and inference.

\subsection{Training and Cost Accounting}
\label{sec:training}

The sparse branch consumes only the selected query-key block pairs under
an online softmax and is a standalone TileLang kernel; routing is
recomputed per layer from that layer's pooled descriptors, while the
budget ratio is fixed once per denoising step by the schedule. BRAID adds
a small trainable set---$W_l$, each block's self-attention output
projection, and the subband gains $g_{h,s}$---optimized under the
unchanged flow-matching velocity objective; no auxiliary loss is
introduced, and every added path is exactly inactive at initialization.
Fine-tuning starts from the released 1.3B checkpoint on ${\sim}$1.4k short
clips with dense captions: AdamW (lr $6\times10^{-6}$, weight decay 0.01;
subband gains separate, zero decay, lr $10^{-3}$), bf16 with fp32 master
weights, effective batch 4, 3 epochs (${\approx}$1{,}000 updates), timesteps
in $[0.02,1.0]$, schedule as above, identical at inference. SLA is
fine-tuned at the same budget, scope, optimizer, and step count; Dense is
the released model as-is.

The arithmetic scope is one forward denoising step of the fixed
instantiation. In the shared-scope ledger, both sparse methods come in at
$38.2\%$ of the dense per-step total: the selected-attention path costs
$2.9\!\times\!10^{13}$ against $2.0\!\times\!10^{14}$ dense, the linear
complement and pooled routing add $1.2\!\times\!10^{12}$ and
$2.7\!\times\!10^{10}$, and the FFN, modulation, and projection terms
($7.3\!\times\!10^{13}$ shared) are budget-independent. The
selected-branch cost is the token-weighted density of the dense attention
term (tracking $\rho$ up to single-block rounding) and the per-step total
is affine in $\rho$; SLA rounds its nominal $\rho=0.15$ to $76$ of $512$
key blocks (effective density $0.148$), and BRAID's subband complement
counts the same accumulation terms as the flat one.

\section{Experiments}\label{sec:exp}

\subsection{Protocol and Claim Boundaries}
\label{sec:protocol}

The scored comparison covers 800 prompts rendered under 5 seeds with the
same sampler (50 steps, CFG 5.0) and nominal block budget 0.15 on every
arm, scored by the standard VBench suite~\cite{huang2024vbench}; the
prompt-following row is that suite's VQAScore~\cite{lin2024vqascore}
(Qwen2.5-VL-7B judge, official v3.1 templates). The mechanism claim is
judged on prompt following: switching the mechanism off must cost more
than $0.005$ points, and a smaller separation in either direction is
reported as undecided at the pre-registered margin rather than as a win.
Appearance, consistency, and motion rows are read alongside so a gain in
one cannot be traded quietly against a loss in another; pixel agreement
with the dense render is deliberately not the axis. Latency is wall-clock
on one NVIDIA H20 (bf16, batch 1, single branch, mean over the 50 sampling
steps after a three-step warm-up); the FLOP ledger stays arithmetic.

\subsection{Results}
\label{sec:results}

\begin{figure}[t]
\centering
\includegraphics[width=\linewidth]{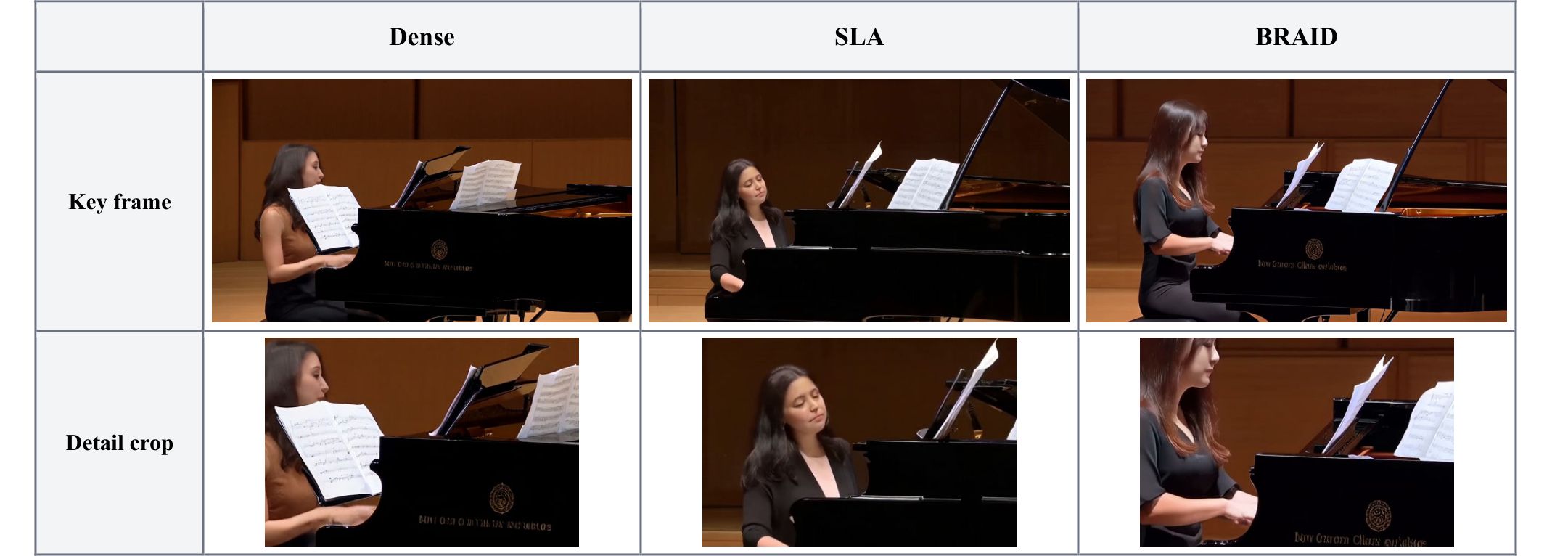}
\caption{Matched run material (pianist prompt): Dense, SLA, and BRAID key
frames and detail crops, every cell rendered under the same seed, sampler,
and block budget; only the attention module differs.}
\label{fig:qual}
\end{figure}

\begin{table}[t]
\centering
\caption{Scores over the 800-prompt evaluation set (5 seeds), one score
per arm per metric. Higher is better on every row; each row has its own
scale. Dense is the exact-attention reference, not a target to reproduce.}
\label{tab:scores}
\small
\begin{tabular}{@{}lrrr@{}}
\toprule
Metric & Dense & SLA & BRAID \\
\midrule
Prompt following (VQAScore) & \textbf{0.5969} & 0.5701 & 0.5878 \\
Aesthetic quality & \textbf{0.6006} & 0.5454 & 0.5591 \\
Subject consistency & 0.9329 & 0.9331 & \textbf{0.9436} \\
Background consistency & 0.9633 & 0.9619 & \textbf{0.9653} \\
Imaging quality & 0.7052 & 0.7106 & \textbf{0.7159} \\
Dynamic degree & \textbf{0.7100} & 0.6200 & 0.6600 \\
Motion smoothness & 0.9843 & 0.9858 & \textbf{0.9859} \\
Temporal stability & 0.9750 & \textbf{0.9768} & 0.9756 \\
\bottomrule
\end{tabular}
\end{table}

Table~\ref{tab:scores} is the main scored comparison. On prompt following,
BRAID reaches 0.5878 against 0.5701 for SLA, a lead of $+0.0177$ over its
sparse-linear predecessor, with the dense reference at 0.5969 ($-0.0091$
relative to it). The lead is not bought with a stiller picture: dynamic degree
0.6600 against 0.6200, motion smoothness at parity. BRAID trails the
reference on prompt following, aesthetic quality, and dynamic degree and
is at parity or above elsewhere; the contribution is the trade-off, not a
reproduction claim.

\begin{table}[t]
\centering
\caption{Mechanism ablation on the same axis: BRAID against the separately
trained arm with the subband gains fixed at $1.0$ (gain-frozen). The
gain-frozen arm keeps the subband arithmetic---Haar splits, four per-subband
summaries, inverse transform---and removes only the learnable gate, so it
measures the gate, not the branch.}\label{tab:ablation}
\begin{tabular}{@{}lcc@{}}
\toprule
Metric & BRAID & \shortstack[l]{gain frozen\\[-2pt]at $1.0$} \\
\midrule
Prompt following (VQAScore) & \textbf{0.5878} & 0.4973 \\
Aesthetic quality & \textbf{0.5591} & 0.5464 \\
Dynamic degree & 0.6600 & \textbf{0.7600} \\
Temporal stability & \textbf{0.9756} & 0.9720 \\
\bottomrule
\end{tabular}
\par\medskip
{\footnotesize Note. Rows not shown (subject and background consistency, imaging quality, motion smoothness) all move by less than 0.012.\par}
\end{table}

Table~\ref{tab:ablation} isolates the mechanism: freezing the subband
gains at one and retraining drops prompt following from 0.5878 to
0.4973---$0.0905$, far beyond the $0.005$ pre-registered margin---so the
scale-structured compensation claim is supported. The gain-frozen arm moves
more (dynamic degree $0.66\to0.76$) while scoring far lower on the prompt
axis: the gains restrict motion to what the prompt licenses; separating
licensed motion from motion as such is future work. A zero-gain arm, which
removes the branch entirely, was not trained and is likewise left open.

Measured latency: over the 50 sampling steps of one branch, the dense
reference averages 2.25 s per forward step, SLA 1.25 s, and BRAID
\textbf{1.19 s}---$52.9\%$ of the dense step, a $1.89\times$ speedup, no
slower than SLA---so the added complement branches cost no step time at
this batch size. Under CFG every arm's wall time approximately doubles;
the measured share is bounded by memory traffic and need not match the
analytical FLOP share.

Figure~\ref{fig:qual} shows matched renders: on a composite prompt
chaining several performer actions with camera movement, BRAID varies
posture and gaze across the clip, the dense reference holds a single
seated reading pose, and SLA moves within a visibly narrower envelope.

\section{Discussion: Why This Matters Where Compute Is Scarce}
\label{sec:discussion}

For this community, the relevant reading of the latency result is
economic: roughly halving the per-step cost of a video diffusion
transformer, at a quality operating point that improves over the published
sparse baseline, lowers the barrier to fine-tuning and evaluating video
generators on a single data-center-class GPU, to serving short clips
without distillation, and to reproducing this paper's own experiment
loop---all arms were measured on one GPU. Three honest caveats: the plain
$(f,h,w)$ layout is required; the mean-field complement cannot restore a
local sparse-branch error; and the evidence covers one backbone and
geometry, with per-component isolation, a temporal-axis extension, and
broader generalization left open.

\section{Conclusion}\label{sec:conclusion}

BRAID---a sink reservation, a budget-accounted top-$k$ schedule, and a
subband-gated linear complement with initialization identities keeping
every added path inactive at the start of training---improves prompt
following over its direct sparse predecessor and exchanges the residual
gap to the exact-attention reference for a $47.1\%$ reduction in per-step
wall-clock time on a single GPU: it earns adoption by moving the sparse
operating point, not by reproducing the dense one.

\end{document}